\documentclass[conference,a4paper]{IEEEtran}
\IEEEoverridecommandlockouts
\usepackage{cite}
\usepackage{amsmath,amssymb,amsfonts}
\usepackage{algorithm}
\usepackage{algorithmic}
\usepackage{graphicx}
\usepackage{textcomp}
\usepackage{xcolor}
\usepackage{booktabs}
\usepackage{multirow}
\usepackage{array}
\usepackage[hyphens]{url}
\usepackage[hidelinks]{hyperref}

\newcommand{\acs}{AC-SMOTE}
\newcommand{\gmean}{\mbox{G-mean}}

\usepackage{eso-pic}
\AddToShipoutPictureBG*
{\AtPageLowerLeft{\put(\LenToUnit{0.6in},\LenToUnit{0.35in})
{\parbox{\dimexpr\paperwidth-1.2in}{\scriptsize \textcopyright~2026 IEEE. Personal use of this material is permitted. Permission from IEEE must be obtained for all other uses, in any current or future media, including reprinting/republishing this material for advertising or promotional purposes, creating new collective works, for resale or redistribution to servers or lists, or reuse of any copyrighted component of this work in other works.}}}}

\begin{document}

\title{Attribution-Constrained SMOTE: A Controlled Evaluation of Explanation-Guided Oversampling for Imbalanced Classification}

\author{\IEEEauthorblockN{Uday Raj}
\IEEEauthorblockA{\textit{Department of Computer Science and Engineering} \\ \textit{Indian Institute of Information Technology Design and Manufacturing} \\ Kurnool, Andhra Pradesh, India \\
rajuday6002@gmail.com}
\and
\IEEEauthorblockN{Monika Sharma}
\IEEEauthorblockA{\textit{Department of Electronics and Communication Engineering} \\ \textit{Indian Institute of Information Technology Design and Manufacturing} \\ Kurnool, Andhra Pradesh, India \\
monikasharma6826@gmail.com}}

\maketitle

\begin{abstract}
SMOTE-derived oversamplers choose interpolation partners and place new points without regard to which features separate the classes. This paper examines whether feature attributions can change this. Attribution-Constrained SMOTE (AC-SMOTE) takes SHAP values from a Random Forest surrogate, uses them to weight the neighbor-search metric, and shortens the interpolation step along features with high attribution. It is compared with seven baselines on ten datasets (imbalance ratio 2.8 to 578) and three classifiers, using repeated cross-validation, Friedman and Wilcoxon tests, and Holm and Benjamini--Hochberg correction. AC-SMOTE improves \gmean{} and balanced accuracy over no resampling, but the other oversamplers do so as well. Against SMOTE, the median \gmean{} difference is below 0.002 for every classifier, no raw-feature win over a SMOTE-family baseline other than ADASYN on AUC-PR with XGBoost survives Holm correction, and equivalence tests over 15 to 16 datasets bound the \gmean{} difference to $\pm0.02$ for all three classifiers. The lowest mean rank reached with Logistic Regression on raw features, and a small deficit with standardized features, do not replicate across seeds. SHAP weights do no better than random or permuted weights; the weighting changes only 10--14\% of the neighbors and does not reduce movement toward the majority class. Extra baselines, tuning, threshold moving and balanced ensembles do not change this. Overall, attribution-guided constraints showed no evidence of benefit over SMOTE.
\end{abstract}

\begin{IEEEkeywords}
imbalanced learning, SMOTE, SHAP, synthetic oversampling, statistical testing
\end{IEEEkeywords}

\section{Introduction}
Classifiers trained on imbalanced data tend to favor the majority class, because ignoring a rare class costs the training objective little. This matters most in fraud detection, medical screening and failure prediction, where a missed minority case costs more than a false alarm \cite{he2009learning}. Data-level remedies do not depend on the learner; the best known is SMOTE \cite{chawla2002smote}, which creates a synthetic minority point on the segment between a minority instance and one of its $k$ nearest minority neighbors. Most later variants \cite{fernandez2018smote} change which instances serve as seeds or clean the data afterwards, but the interpolation step stays the same for every feature.

This uniformity may matter when only a few features separate the classes: a long step along them can carry a synthetic point toward the majority region. This paper studies whether surrogate-model attributions can restrain the step along such features. The resulting method, Attribution-Constrained SMOTE (\acs{}), uses TreeSHAP attributions \cite{lundberg2017unified,lundberg2020local} for a weighted neighbor-search distance and a per-feature reduction of the interpolation step. Feature-weighted neighbor search exists \cite{maldonado2022fw,maldonado2019alternative}, and DIR-SMOTE \cite{malhotra2026dir} uses per-instance SHAP importance to choose which features to perturb (code smell detection). \acs{} instead uses one global surrogate attribution vector both to weight the distance and to shorten the step along high-attribution features. A web search in October 2026 found no other method that does both; it was not exhaustive.

The contributions are: (i)~a formal definition of \acs{} (Section~\ref{sec:method}); (ii)~a leakage-free comparison with seven baselines on ten datasets and three classifiers (Sections~\ref{sec:setup} and~\ref{sec:results}); (iii)~tests of the method's assumptions; and (iv)~equivalence tests bounding the advantage over SMOTE (Section~\ref{sec:equiv}). The outcome is largely negative.

\section{Related Works}
\textit{Oversampling.} Borderline-SMOTE \cite{han2005borderline} generates points near the class boundary, ADASYN \cite{he2008adasyn} favors harder minority instances, SVM-SMOTE \cite{nguyen2011svm} uses a support vector classifier to find borderline instances, SMOTE-Tomek \cite{batista2004study} removes Tomek links afterwards, and K-means SMOTE \cite{douzas2018kmeans} clusters the data first. None of these shortens the step along particular features. Large comparisons \cite{kovacs2019empirical} find rankings depend on dataset and classifier.

\textit{Feature weighting and attribution.} FW-SMOTE \cite{maldonado2022fw} and an earlier variant \cite{maldonado2019alternative} weight or select ranked attributes in the neighborhood distance; interpolation is unchanged. DIR-SMOTE \cite{malhotra2026dir} filters minority instances by density and perturbs only the top-ranked SHAP features of each instance; it is not a baseline. \acs{} takes its weights from SHAP values \cite{lundberg2017unified} of a surrogate and also shortens the step. TreeSHAP \cite{lundberg2020local} gives exact attributions for tree ensembles in polynomial time. Attribution is normally applied to a trained model; here it shapes the training set.

\section{Methods}\label{sec:methods}
\subsection{Problem Statement and Assumptions}
Let $\mathcal{D}=\{(x_i,y_i)\}_{i=1}^{n}$ with $x_i\in\mathbb{R}^d$ and $y_i\in\{0,1\}$, where label 1 is the minority class, $n_{\min}=|\{i:y_i=1\}|$ and $n_{\max}=n-n_{\min}$. A resampler returns all original points plus $n_{\max}-n_{\min}$ synthetic minority points (1:1 balance). Assumed: (a)~numeric features; (b)~the resampler, including the surrogate, sees only the training partition of each fold; and (c)~synthetic points carry the minority label. Neither a tree-based classifier nor standardized features are assumed.

\subsection{Attribution-Constrained SMOTE}\label{sec:method}
\acs{} keeps the seed--neighbor--interpolate structure of SMOTE and changes the last two steps using an attribution vector $\hat{w}\in[0,1]^d$ (Algorithm~\ref{alg:acs}).

\textit{Phase 1: attribution vector.} A Random Forest surrogate \cite{breiman2001random} with 50 trees and maximum depth 6 is fitted to the training fold, without class weighting. TreeSHAP gives the matrix $\Phi\in\mathbb{R}^{n_{\min}\times d}$ of SHAP values for the minority-class output on the minority instances. The global importance of feature $j$ is defined in \eqref{eq:w}:
\begin{equation}
w_j=\frac{1}{n_{\min}}\sum_{i=1}^{n_{\min}}|\Phi_{i,j}|,
\label{eq:w}
\end{equation}
$w$ is then min--max normalized to $\hat{w}$, so that the most important feature has weight 1 and the least important weight 0 in every fold. If all $w_j$ are equal, $\hat{w}_j=0.5$.

\textit{Phase 2: attribution-weighted neighbor search.} The weighted distance between minority points $u,v$ is given by \eqref{eq:d}:
\begin{equation}
d_w(u,v)=\sqrt{\sum_{j=1}^{d}\bigl(1+\alpha\hat{w}_j\bigr)(u_j-v_j)^2},
\label{eq:d}
\end{equation}
with $\alpha\ge 0$. The $k$ nearest minority neighbors of every minority point are found from the full $n_{\min}\times n_{\min}$ matrix of $d_w$.

\textit{Phase 3: constrained interpolation.} A seed $x_i$ is drawn uniformly from the minority class and a neighbor $x_{nn}$ uniformly from its $k$ neighbors. With $\lambda\sim U(0,1)$, the per-feature step and the new point follow \eqref{eq:step}:
\begin{equation}
\lambda_j=\lambda\,(1-\beta\hat{w}_j),\qquad x^{\mathrm{synth}}_j=x_{i,j}+\lambda_j\,(x_{nn,j}-x_{i,j}),
\label{eq:step}
\end{equation}
with $\beta\in[0,1]$, so $1-\beta\hat{w}_j\in[0,1]$ and no clipping is needed. The defaults are $k=5$ (the SMOTE default), $\alpha=2$ and $\beta=0.7$, moderate nominal values (a distance weight of at most 3, a step shortened by at most 70\%) used unchanged for every dataset and classifier unless stated otherwise. Nested tuning is in Section~\ref{sec:tuning}, parameter sweeps in the supplement.

\begin{algorithm}[t]\footnotesize
\caption{AC-SMOTE}\label{alg:acs}
\begin{algorithmic}[1]
\REQUIRE training fold $(X,y)$; $k,\alpha,\beta$; $m\leftarrow n_{\max}-n_{\min}$
\STATE fit surrogate RF on $(X,y)$; $\Phi\leftarrow$ TreeSHAP$(X_{\min})$; $\hat{w}\leftarrow$ min--max$\big(\mathrm{mean}_i|\Phi_{ij}|\big)$
\STATE $N\leftarrow k$ nearest minority neighbors of each minority row under $d_w$
\FOR{$t=1$ \TO $m$}
\STATE draw $i$, $nn\in N_i$, $\lambda\sim U(0,1)$; $x^{(t)}_j\leftarrow x_{i,j}+\lambda(1-\beta\hat{w}_j)(x_{nn,j}-x_{i,j})$
\ENDFOR
\RETURN $(X\cup\{x^{(t)}\},\; y\cup\{1\}^m)$
\end{algorithmic}
\end{algorithm}

\textit{Properties.} \emph{(P1) Reduction.} With $\alpha=\beta=0$, $d_w$ is Euclidean and $\lambda_j=\lambda$ for all $j$, so \acs{} has the same generating process as SMOTE.

\emph{(P2) Bounded displacement.} For every $j$, $x^{\mathrm{synth}}_j$ lies between $x_{i,j}$ and $x_{nn,j}$, and $|x^{\mathrm{synth}}_j-x_{i,j}|\le(1-\beta\hat{w}_j)\,|x_{nn,j}-x_{i,j}|$. On the most important feature the largest step is therefore $1-\beta$ of SMOTE's. Because the $\lambda_j$ differ, the point lies in the box spanned by seed and neighbor but not on the segment joining them.

\emph{(P3) Uniform weights.} If $\hat{w}_j=c$ for all $j$, neighbor sets equal the Euclidean ones and every step is scaled by $1-\beta c$. A uniform control removes feature-specific weighting but keeps a global step shortening ($c=0.5$ in the ablation: 35\%).

\emph{(P4) Scale dependence.} Since $1+\alpha\hat{w}_j\le 1+\alpha$, attribution changes a feature's contribution to the squared distance by at most a factor of 3 at $\alpha=2$, whereas differences in units between raw features are often far larger; like SMOTE's, $d_w$ is not scale-invariant.

\subsection{Data, Methods and Classifiers}\label{sec:setup}
Table~\ref{tab:data} lists the ten datasets by imbalance ratio (IR). Eight come from the imbalanced-learn benchmark collection \cite{lemaitre2017imbalanced}; credit-card fraud and telco churn are real-world sets obtained from OpenML. The credit-card file has V1--V28 and Amount ($d=29$; no Time column); telco categoricals were one-hot encoded and missing \texttt{TotalCharges} set to zero. The sets cover IR 2.8 to 578 and 6 to 93 features; no other selection criterion was applied. Six further binary benchmark sets (yeast\_me2, pen\_digits, letter\_img, optical\_digits, sick\_euthyroid, coil\_2000) enter only the equivalence analysis. Features are used as provided, so every resampler receives identical input; standardized reruns are in Section~\ref{sec:std}.

\begin{table}[t]
\caption{Datasets (minority $n_{\min}$, majority $n_{\max}$, imbalance ratio)}\label{tab:data}
\centering\footnotesize
\setlength{\tabcolsep}{4pt}
\begin{tabular}{@{}lrrrrr@{}}
\toprule
Dataset & $n$ & $d$ & $n_{\min}$ & $n_{\max}$ & IR \\
\midrule
telco\_churn & 7043 & 30 & 1869 & 5174 & 2.77 \\
ecoli & 336 & 7 & 35 & 301 & 8.60 \\
satimage & 6435 & 36 & 626 & 5809 & 9.28 \\
spectrometer & 531 & 93 & 45 & 486 & 10.80 \\
car\_eval\_34 & 1728 & 21 & 134 & 1594 & 11.90 \\
oil & 937 & 49 & 41 & 896 & 21.85 \\
wine\_quality & 4898 & 11 & 183 & 4715 & 25.77 \\
mammography & 11183 & 6 & 260 & 10923 & 42.01 \\
abalone\_19 & 4177 & 10 & 32 & 4145 & 129.53 \\
creditcard & 284807 & 29 & 492 & 284315 & 577.88 \\
\bottomrule
\end{tabular}
\end{table}

The seven baselines are no resampling, random oversampling (ROS), SMOTE, Borderline-SMOTE, ADASYN, SVM-SMOTE and SMOTE-Tomek, all from imbalanced-learn with default settings and a fixed random state, balancing the training fold 1:1. For SVM-SMOTE and SMOTE-Tomek the majority class is first undersampled at random to 20\,000 rows, which affects only creditcard. The classifiers are Logistic Regression (LR; at most 1000 iterations), Random Forest (RF; 200 trees) \cite{breiman2001random} and XGBoost (XGB; 200 trees) \cite{chen2016xgboost}, otherwise with library defaults \cite{pedregosa2011scikit}.

\subsection{Protocol and Statistics}\label{sec:protocol}
Repeated stratified 5-fold cross-validation with 3 repeats (seed 42) gives 15 folds for every dataset--classifier--method cell. In every fold the split comes first, the resampler is fitted on the training part only, and the test part is never resampled. The scores are minority-class F1, AUC-PR (average precision), Matthews correlation coefficient (MCC), \gmean{} \cite{kubat1997addressing} and balanced accuracy; all but AUC-PR use the default decision rule. Fold scores are averaged within each dataset before any test. Following Dem\v{s}ar \cite{demsar2006statistical}, the Friedman test is applied across the eight methods (10 datasets as blocks), with Nemenyi critical difference $\mathrm{CD}=3.32$ ($k=8$, $N=10$, $\alpha=0.05$) for critical-difference diagrams, and \acs{} is compared with each baseline by a two-sided exact Wilcoxon signed-rank test, with pairwise adjustment as discussed by Garc\'ia and Herrera \cite{garcia2008extension}. A family consists of the seven comparisons for one setting (LR, RF, XGB or standardized LR) and one metric, giving 20 families; Holm \cite{holm1979simple} (family-wise error rate) and Benjamini--Hochberg (BH) \cite{benjamini1995controlling} (false discovery rate) adjustments are applied within families only, and both are reported. With $N=10$ the smallest attainable two-sided $p$ is 0.002, or 0.0137 after Holm adjustment over seven comparisons. Tuning and calibration use one-sided tests in favor of \acs{}, unadjusted. The raw-feature comparisons with the seven baselines are the main analysis; every other analysis is exploratory, including the standardized reruns, which were added after the raw-feature results had been seen. The settings of the additional experiments are listed in the supplement.

Absence of significance is not evidence of equivalence. \acs{} is therefore also compared with SMOTE on dataset-level \gmean{} (and balanced accuracy, in the supplement) by two one-sided Wilcoxon signed-rank tests (TOST) \cite{schuirmann1987comparison,lakens2017equivalence} at margins of $\pm0.01$ and $\pm0.02$, a 95\% percentile bootstrap interval for the median difference (20\,000 resamples), and the minimum difference detectable at 80\% power by a paired $t$-test with the observed standard deviation (an approximation at $N=10$). The margins were chosen after the data had been seen; TOST $p$-values are Holm-adjusted across the settings of Table~\ref{tab:equiv}. Code, configurations, per-fold results and supplementary tables are available at \url{https://github.com/udayraj1238/Explanation-Guided-Synthetic-Oversampling-for-Imbalanced-Classification}.

\section{Results and Discussion}\label{sec:results}
\subsection{Overall Ranking}
\begin{figure*}[t]
\centering
\includegraphics[width=0.94\textwidth]{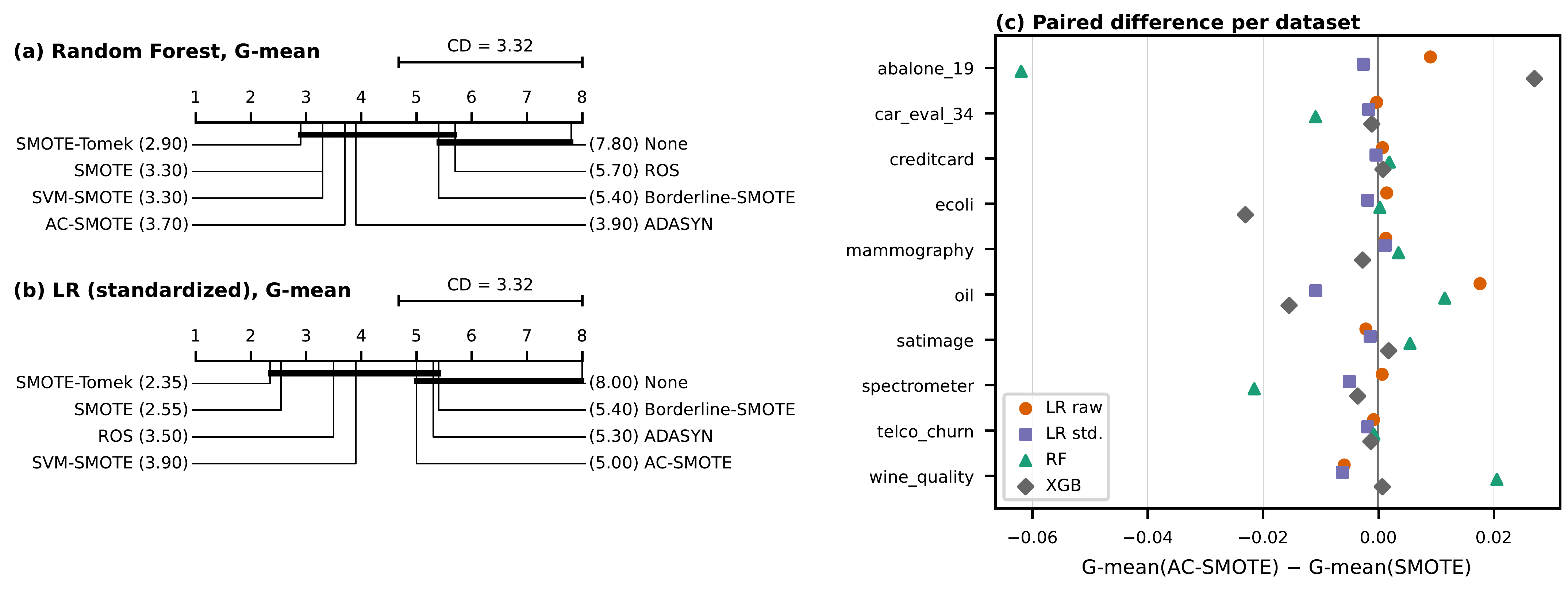}
\caption{(a), (b) Critical-difference diagrams on \gmean{} (methods joined by a bar are not significantly different at $\alpha=0.05$ under the Nemenyi test). (c) Dataset-level \gmean{} difference between \acs{} and SMOTE; each marker is one dataset and classifier setting.}\label{fig:cd}
\end{figure*}

Table~\ref{tab:ranks} gives mean ranks. The Friedman test rejects equality of the eight methods on \gmean{} and balanced accuracy for all three classifiers (\gmean{}: $\chi^2=25.4$, 32.7 and 26.7 for LR, RF and XGB, all $p<0.001$), but on F1, AUC-PR and MCC only for LR ($p\le0.027$; $p\ge 0.13$ for RF and XGB), so those columns are descriptive for the tree ensembles. With raw-feature LR, \acs{} has the lowest mean \gmean{} and balanced-accuracy ranks (3.00), ahead of SMOTE-Tomek and SMOTE (3.40--3.70); with RF and XGB its \gmean{} ranks (3.70, 4.10) are mid-field. Rank differences below the Nemenyi critical difference (3.32) are not significant: in Fig.~\ref{fig:cd}(a), \acs{} is separated only from None.

\begin{table*}[t]
\caption{Mean ranks over the ten datasets (lower is better; best per column in bold). Standardized LR is the rerun of Section~\ref{sec:std}.}\label{tab:ranks}
\centering\footnotesize
\setlength{\tabcolsep}{3.5pt}
\renewcommand{\arraystretch}{0.92}
\begin{minipage}[t]{0.49\textwidth}\centering
\begin{tabular}{@{}lccccc@{}}
\toprule
Method & F1 & AUC-PR & MCC & G-mean & Bal.\,Acc \\
\midrule
\multicolumn{6}{l}{\textit{Logistic Regression (raw features)}}\\
None & 5.00 & 3.60 & 4.70 & 7.60 & 7.60 \\
ROS & 5.70 & 5.50 & 5.60 & 3.90 & 3.70 \\
SMOTE & 3.70 & 3.70 & 3.80 & 3.70 & 3.60 \\
Borderline-SMOTE & 5.20 & 6.50 & 5.40 & 5.50 & 5.60 \\
ADASYN & 6.20 & 5.70 & 6.10 & 4.70 & 4.90 \\
SVM-SMOTE & \textbf{2.40} & 4.10 & \textbf{2.70} & 4.20 & 4.00 \\
SMOTE-Tomek & 3.40 & \textbf{3.00} & 3.50 & 3.40 & 3.60 \\
AC-SMOTE & 4.40 & 3.90 & 4.20 & \textbf{3.00} & \textbf{3.00} \\
\midrule
\multicolumn{6}{l}{\textit{Random Forest}}\\
None & 6.40 & 3.70 & 5.70 & 7.80 & 7.70 \\
ROS & 4.50 & \textbf{3.20} & 4.00 & 5.70 & 5.70 \\
SMOTE & \textbf{3.50} & 4.00 & \textbf{3.60} & 3.30 & 3.30 \\
Borderline-SMOTE & 4.30 & 6.20 & 4.50 & 5.40 & 5.60 \\
ADASYN & 5.20 & 5.50 & 5.70 & 3.90 & 3.90 \\
SVM-SMOTE & 3.70 & 4.10 & 3.80 & 3.30 & 3.20 \\
SMOTE-Tomek & 3.80 & 4.80 & 4.00 & \textbf{2.90} & \textbf{2.70} \\
AC-SMOTE & 4.60 & 4.50 & 4.70 & 3.70 & 3.90 \\
\bottomrule
\end{tabular}
\end{minipage}\hfill
\begin{minipage}[t]{0.49\textwidth}\centering
\begin{tabular}{@{}lccccc@{}}
\toprule
Method & F1 & AUC-PR & MCC & G-mean & Bal.\,Acc \\
\midrule
\multicolumn{6}{l}{\textit{XGBoost}}\\
None & 6.20 & 4.30 & 5.40 & 8.00 & 7.60 \\
ROS & 4.20 & 4.80 & 4.10 & 5.10 & 5.10 \\
SMOTE & \textbf{3.70} & 4.30 & \textbf{4.00} & 3.60 & 3.80 \\
Borderline-SMOTE & 3.80 & 5.50 & 4.10 & 4.20 & 4.20 \\
ADASYN & 4.70 & 5.70 & 5.00 & 4.00 & 4.00 \\
SVM-SMOTE & 4.20 & \textbf{3.20} & 4.20 & 3.70 & 3.70 \\
SMOTE-Tomek & 4.60 & 4.40 & 4.90 & \textbf{3.30} & \textbf{3.20} \\
AC-SMOTE & 4.60 & 3.80 & 4.30 & 4.10 & 4.40 \\
\midrule
\multicolumn{6}{l}{\textit{Logistic Regression (standardized)}}\\
None & 4.60 & \textbf{1.80} & 3.80 & 8.00 & 8.00 \\
ROS & 5.10 & 6.20 & 4.50 & 3.50 & 3.50 \\
SMOTE & 3.25 & 3.85 & 3.35 & 2.55 & 2.55 \\
Borderline-SMOTE & 5.20 & 5.90 & 5.90 & 5.40 & 5.70 \\
ADASYN & 6.70 & 5.40 & 6.60 & 5.30 & 5.10 \\
SVM-SMOTE & \textbf{2.10} & 4.50 & \textbf{2.70} & 3.90 & 3.80 \\
SMOTE-Tomek & 3.25 & 3.75 & 3.35 & \textbf{2.35} & \textbf{2.35} \\
AC-SMOTE & 5.80 & 4.60 & 5.80 & 5.00 & 5.00 \\
\bottomrule
\end{tabular}
\end{minipage}
\end{table*}

\subsection{Pairwise Comparisons}
Table~\ref{tab:pairwise} gives wins/losses and Holm-adjusted $p$ against each baseline; tables for AUC-PR, MCC and balanced accuracy, with raw and adjusted $p$ and effect sizes, are in the supplement. Against no resampling, \acs{} wins on \gmean{} on 10 of 10 datasets for every setting (Holm $p=0.014$) and on balanced accuracy on 10, 10 and 9 for LR, RF and XGB (Holm $p\le0.027$), but every oversampler beats None in mean rank (Table~\ref{tab:ranks}), so this concerns oversampling in general. Among SMOTE-family baselines on raw features, one comparison survives Holm correction: \acs{} beats ADASYN on AUC-PR with XGBoost (9 wins, 1 loss, $p=0.027$). Because families are not adjusted against each other, isolated results are fragile: over all 140 comparisons Holm retains none (smallest adjusted $p=0.27$) and BH at 5\% retains 18.

Against SMOTE, the median \gmean{} differences are $+0.0007$ (LR), $+0.0010$ (RF) and $-0.0012$ (XGB). Most individual differences lie within $\pm 0.01$ (Fig.~\ref{fig:cd}(c)); the largest ($-0.062$ RF, $+0.027$ XGB, $+0.009$ LR) are all on abalone\_19 (32 minority instances) and change sign across classifiers. Over six seeds (42, 123, 2026, 7, 99, 314; five methods, nine datasets without creditcard), \acs{} has a lower mean \gmean{} rank than SMOTE in only 2 seeds with LR, 2 with RF and 3 with XGB, and the seed-averaged median differences are $+0.0004$, $-0.0004$ and $+0.0016$ (all $p\ge0.57$).

\begin{table*}[t]
\caption{\acs{} versus each baseline: wins/losses over the ten datasets (Holm-adjusted $p$). Bold: Holm $p<0.05$. LR: raw features; LR-std: standardized (exploratory).}\label{tab:pairwise}
\centering\footnotesize
\setlength{\tabcolsep}{4pt}
\begin{tabular}{@{}lcccccccc@{}}
\toprule
 & \multicolumn{4}{c}{G-mean} & \multicolumn{4}{c}{F1-score} \\
\cmidrule(lr){2-5}\cmidrule(lr){6-9}
vs.\ & LR & RF & XGB & LR-std & LR & RF & XGB & LR-std \\
\midrule
None & \textbf{10/0 (.014)} & \textbf{10/0 (.014)} & \textbf{10/0 (.014)} & \textbf{10/0 (.014)} & 6/4 (1.00) & 7/3 (.588) & 7/3 (.588) & 5/5 (1.00) \\
ROS & 6/4 (1.00) & 8/2 (.223) & 7/3 (.504) & 2/8 (.697) & 9/1 (.068) & 5/5 (1.00) & 6/4 (1.00) & 4/6 (1.00) \\
SMOTE & 6/4 (1.00) & 6/4 (1.00) & 4/6 (1.00) & \textbf{1/9 (.029)} & 3/7 (1.00) & 3/7 (1.00) & 3/7 (1.00) & \textbf{0/10 (.014)} \\
Borderline-SMOTE & 9/1 (.223) & 7/3 (.223) & 5/5 (1.00) & 7/3 (.148) & 7/3 (1.00) & 5/5 (1.00) & 3/7 (1.00) & 5/5 (1.00) \\
ADASYN & 8/2 (.527) & 4/6 (1.00) & 5/5 (1.00) & 6/4 (1.00) & 8/2 (.098) & 6/4 (.961) & 6/4 (1.00) & 7/3 (.336) \\
SVM-SMOTE & 6/4 (1.00) & 4/6 (1.00) & 4/6 (1.00) & 4/6 (1.00) & 1/9 (.082) & 3/7 (1.00) & 4/6 (1.00) & \textbf{0/10 (.014)} \\
SMOTE-Tomek & 5/5 (1.00) & 4/6 (1.00) & 4/6 (1.00) & \textbf{0/10 (.014)} & 2/8 (.422) & 5/5 (1.00) & 5/5 (1.00) & \textbf{1/9 (.020)} \\
\bottomrule
\end{tabular}
\end{table*}

\subsection{Feature Standardization (Exploratory)}\label{sec:std}
LR is scale-sensitive, and so are Euclidean neighbor searches (P4). The LR experiment was repeated (seed 42) with a standard scaler fitted on each training fold before resampling (LR-std in Tables~\ref{tab:ranks} and~\ref{tab:pairwise}). The mean \gmean{} rank of \acs{} moves from 3.00 to 5.00, behind SMOTE (2.55) and SMOTE-Tomek (2.35). It beats SMOTE on 1 of 10 datasets (median difference $-0.0019$, Holm $p=0.029$). This deficit is small and not stable. Standardized RF and XGB show none: \acs{} has the lowest mean \gmean{} rank of the eight methods (3.00 and 3.30; SMOTE 3.17 and 4.25), the median differences to SMOTE are $+0.0013$ and $+0.0014$, and no comparison with a baseline other than None survives Holm correction. For LR with seeds 123 and 2026 the median differences are $0.0000$ and $-0.0008$ ($p=0.73$ and $0.20$; seed-averaged median $-0.0009$, $p=0.13$).

\subsection{Equivalence and Precision}\label{sec:equiv}
Table~\ref{tab:equiv} reports the dataset-level \gmean{} difference between \acs{} and SMOTE, with the six further datasets added to the raw-feature settings (RF was not run on creditcard). The 95\% intervals for the median include zero for all raw settings, and none is compatible with a median advantage above 0.006. Equivalence within $\pm0.02$ is supported in all six settings (Holm $p\le0.020$) but within $\pm0.01$ only for LR, raw and standardized. The LR-std interval lies below zero, a small deficit inside the margin. The minimum detectable difference (MDD) is 0.003--0.004 for LR and 0.010--0.018 for the tree ensembles. Balanced accuracy gives tighter bounds. Two larger datasets and creditcard with all methods trained on the same 20\,000-row capped fold agree (mean \gmean{} differences $\le0.003$, fold-level $p\ge0.25$).

\begin{table}[t]
\caption{Equivalence of \acs{} and SMOTE on dataset-level \gmean{} ($N$ datasets). MDD: minimum detectable difference (80\% power). $p_{\delta}$: TOST $p$ at margin $\pm\delta$, Holm-adjusted over six settings.}\label{tab:equiv}
\centering\footnotesize
\setlength{\tabcolsep}{2.5pt}
\begin{tabular}{@{}lcccrr@{}}
\toprule
Setting ($N$) & Median & 95\% CI & MDD & $p_{0.01}$ & $p_{0.02}$ \\
\midrule
LR raw (16) & +0.0003 & [-0.0011, +0.0014] & 0.0042 & $<$.001 & $<$.001 \\
RF raw (15) & +0.0002 & [-0.0051, +0.0055] & 0.0159 & .131 & .020 \\
XGB raw (16) & -0.0008 & [-0.0066, +0.0006] & 0.0095 & .131 & $<$.001 \\
\midrule
LR std (10) & -0.0019 & [-0.0051, -0.0011] & 0.0034 & .010 & .004 \\
RF std (9) & +0.0013 & [-0.0080, +0.0055] & 0.0139 & .131 & .012 \\
XGB std (10) & +0.0014 & [-0.0092, +0.0134] & 0.0181 & .131 & .020 \\
\bottomrule
\end{tabular}
\end{table}

\subsection{Ablation and Diagnostics}\label{sec:abl}
Table~\ref{tab:attr} gives mean \gmean{} over the nine datasets without creditcard for \acs{} with uniform ($c=0.5$), random and shuffled SHAP weights, distance weighting only ($\beta=0$), step shortening only ($\alpha=0$), and three other surrogates (class-balanced RF, SHAP over all rows, logistic regression). The entries span at most 0.010 per classifier, and no variant differs from \acs{} after Holm correction (Friedman $p\ge0.21$), except that SMOTE beats \acs{} with standardized LR (Holm $p\le0.047$). Random (0.8221, 0.7241, 0.7276) and permuted weights (0.8210, 0.7214, 0.7277) match the SHAP weights (0.8236, 0.7254, 0.7272) for LR, RF and XGB, so the content of the attributions adds nothing; maximum, rank and shrunk normalizations of the weights behave alike (Friedman $p\ge0.45$).

\begin{table}[t]
\caption{Mean \gmean{} over nine datasets (seed 42) for \acs{} with alternative weights and surrogates; LR-std: standardized features.}\label{tab:attr}
\centering\footnotesize
\setlength{\tabcolsep}{4.5pt}
\begin{tabular}{@{}lcccc@{}}
\toprule
Variant & LR & RF & XGB & LR-std \\
\midrule
SMOTE & 0.8213 & 0.7282 & 0.7292 & 0.8237 \\
\midrule
AC-SMOTE (SHAP) & 0.8236 & 0.7254 & 0.7272 & 0.8203 \\
Uniform weights & 0.8226 & 0.7227 & 0.7217 & 0.8230 \\
Random weights & 0.8221 & 0.7241 & 0.7276 & 0.8237 \\
Permuted SHAP & 0.8210 & 0.7214 & 0.7277 & 0.8229 \\
$\alpha$ only ($\beta=0$) & 0.8245 & 0.7190 & 0.7213 & 0.8230 \\
$\beta$ only ($\alpha=0$) & 0.8227 & 0.7251 & 0.7193 & 0.8217 \\
\midrule
Balanced surrogate & 0.8205 & 0.7259 & 0.7260 & 0.8219 \\
SHAP, all rows & 0.8220 & 0.7238 & 0.7286 & 0.8210 \\
Linear surrogate & 0.8243 & 0.7257 & 0.7273 & 0.8216 \\
\bottomrule
\end{tabular}
\end{table}

Per-fold diagnostics (supplement): on raw features the weighted 5-NN sets share on average 90\% of their members with plain Euclidean 5-NN (86\% after standardization). The mean step of \acs{} is 0.40 of the seed-to-neighbor distance against 0.50 for SMOTE, and 14\% against 10\% of its points are near-duplicates (step below a tenth of that distance). The share of synthetic points that end up closer to the majority class than their seed is 0.62 for both methods (0.64 after standardization), so the step constraint does not reduce movement toward the majority class. Attribution vectors are fairly stable across folds (mean pairwise Spearman 0.89 for SHAP, 0.84 for a linear surrogate).

\subsection{Tuning, Additional Baselines and Thresholds}\label{sec:tuning}
Nested tuning of $\alpha\in\{1,2,4\}$ and $\beta\in\{0.3,0.7,1.0\}$ (mildest values chosen most often) improved \gmean{} over matched 100-tree defaults by 0.005 for RF (one-sided $p=0.097$) and 0.000 for XGB ($p=0.58$). Tuning SMOTE's $k$ (nine values from 2 to 17) did not help either, and tuned \acs{} does not beat tuned SMOTE (0.7422 vs.\ 0.7424 for RF, 0.7499 vs.\ 0.7446 for XGB; one-sided $p=0.50$ and 0.14). Tuning $k\in\{3,5,7,11\}$ for ADASYN, Borderline-SMOTE and SMOTE-Tomek gives no significant gain (one-sided $p\ge0.06$), and tuned \acs{} is not better than any of them after Holm correction (smallest $p=0.039$, against Borderline-SMOTE with RF).

Against a re-implementation of FW-SMOTE (Fisher-score weights, Minkowski $p=\infty$ or 2), \acs{} shows no significant \gmean{} difference in any of six classifier-by-scaling settings (medians within $\pm0.017$, $p\ge0.07$), except F1 with standardized LR, where FW-SMOTE is ahead ($p=0.006$, uncorrected). K-means SMOTE is weaker (\acs{} ahead with LR, $p=0.002$ raw, 0.027 standardized), but it needed looser settings in most folds (plain SMOTE fallback in 17--24\%).

Tuning the decision threshold on an inner 25\% split (maximizing F1 or \gmean{}) raises F1 and MCC for all eight methods: at F1-tuned thresholds None, SMOTE and \acs{} all reach F1 of 0.53--0.54 (LR), 0.59 (RF) and 0.61--0.62 (XGB), so oversampling no longer beats no resampling in F1 or MCC. \acs{} and SMOTE stay indistinguishable (median differences within $\pm0.005$) except MCC with XGB at F1-tuned thresholds, where SMOTE is ahead (9 of 10 datasets, Holm $p=0.027$ over seven baselines); \acs{} is ahead of Borderline-SMOTE in \gmean{} with RF (9/0, Holm $p=0.027$). Balanced Random Forest and EasyEnsemble reach \gmean{} 0.859 and 0.855, 0.07--0.08 above RF or XGB with SMOTE, but with lower default-threshold F1 (0.49, 0.41 against 0.58, 0.63).

\subsection{Calibration}
On ten datasets, no oversampler improved the mean Brier score or expected calibration error over None for any classifier (LR Brier score 0.039 for None against 0.097 for \acs{} and 0.095 for SMOTE), so the degradation comes from 1:1 oversampling. \acs{} is not significantly better calibrated than SMOTE, and with LR slightly worse (10 of 10 datasets, $p=0.002$).

\subsection{Computational Cost}
Resampling alone (one training fold per dataset, median of 5 repeats) takes 0.07--0.29 s for \acs{} on eight datasets, 1.7 s on telco churn and 8.8 s on creditcard, which is 13--126 times SMOTE (0.001--0.05 s; 0.2 s on creditcard). The surrogate fit dominates on small datasets, SHAP on telco churn ($n_{\min}\approx1500$), and the Python generation loop on creditcard.

\subsection{Discussion and Limitations}\label{sec:disc}
In every setting tested, \acs{} performed like SMOTE, with no feature-specific benefit. The diagnostics explain why: the weighting changes only one neighbor in ten, the shorter steps give more near-duplicates, and movement toward the majority class does not fall.

Limitations: (1)~Even with 15--16 datasets the minimum detectable \gmean{} difference is 0.004 (LR) to 0.016 (RF), the equivalence margins were chosen post hoc, and analyses beyond the main grid are exploratory. (2)~FW-SMOTE is a re-implementation, not the authors' code, and K-means SMOTE often fell back to looser settings. (3)~RF was run on creditcard only with a capped majority. (4)~The extended experiments ran in a newer software environment: LR and XGB reproduced the original results exactly, RF differed by at most 0.027 per dataset (median 0). (5)~The calibration run standardizes LR. (6)~All datasets are tabular and binary, only 1:1 balancing was studied, and the literature search was not systematic. Practitioners may prefer plain SMOTE, a tuned threshold or a balanced ensemble.

\section{Conclusion}
This paper defined AC-SMOTE, which uses SHAP attributions from a surrogate to weight neighbor search and shorten the interpolation step along informative features, and compared it with seven baselines on ten datasets and three classifiers. Relative to SMOTE and the other SMOTE-family baselines it shows no significant advantage after correction, and equivalence tests over 15--16 datasets rule out a median \gmean{} advantage above about 0.006 on raw features. Its best raw-feature result with Logistic Regression and its deficit with standardized features reverse across seeds, random and permuted weights perform as well as SHAP, and the weighting changes only one neighbor in ten. FW-SMOTE, K-means SMOTE, tuning, threshold moving and balanced ensembles do not alter this. Future work should extend the evaluation to multiclass data and to a systematic literature search on attribution-guided oversampling.

\end{document}